%% file: main.tex
\pdfoutput=1
\documentclass[sigconf,nonacm]{cargoaamas}
\setcopyright{none}
\hypersetup{keeppdfinfo=true}
\microtypesetup{expansion=false}
\title[CARGO]{CARGO: Capacity-Aligned Routing via Generated Orders for the \texorpdfstring{$k$}{k}-Delivery Traveling Salesman Problem}
\author{Jiajun He}
\affiliation{%
  \department{College of Computer Science and Technology}
  \institution{Zhejiang University}
  \city{Hangzhou}
  \country{China}}
\email{jiajunhe@zju.edu.cn}

\ifdefined\pdfglyphtounicode
  \pdfglyphtounicode{parenleftbig}{0028}
  \pdfglyphtounicode{parenrightbig}{0029}
  \pdfglyphtounicode{parenleftbigg}{0028}
  \pdfglyphtounicode{parenrightbigg}{0029}
  \pdfglyphtounicode{ceilingleftbigg}{2308}
  \pdfglyphtounicode{ceilingrightbigg}{2309}
  \pdfglyphtounicode{braceleftBigg}{007B}
  \pdfglyphtounicode{bracketleftBigg}{005B}
  \pdfglyphtounicode{bracketrightBigg}{005D}
  \pdfglyphtounicode{summationdisplay}{2211}
\fi

\newcommand{\kd}{$k$-dTSP}
\newcommand{\softmax}{\operatorname{softmax}}
\newcommand{\spx}{\operatorname{softplus}}
\newcommand{\rng}{\mathrm{rng}}
\newcommand{\cir}{\mathrm{circ}}
\newcommand{\rte}{\mathrm{route}}
\newcommand{\NormMemory}{\overline M}
\newcommand{\Openings}{\mathcal V}
\newcommand{\Variants}{\mathcal Q}
\newcommand{\RouteSet}{\mathcal R}
\newcommand{\Cvalid}{\mathcal C_{\mathrm{valid}}}
\newcommand{\argmin}{\operatorname*{arg\,min}}
\newcommand{\bks}{c^\star}
\newcommand{\Tab}[1]{Table~\ref{tab:#1}}
\newcommand{\Fig}[1]{Figure~\ref{fig:#1}}
\newcommand{\Prop}[1]{Proposition~\ref{prop:#1}}
\newcommand{\eqn}[1]{Eq.~\eqref{eq:#1}}
\newcommand{\lead}[1]{\paragraph{#1}}
\newcommand{\celltwo}[2]{\shortstack{#1\\(#2)}}
\newcommand{\tblsetup}{\centering\small\setlength{\tabcolsep}{5pt}}
\theoremstyle{acmplain}
\newtheorem{proposition}{Proposition}

\begin{abstract}
Bike-sharing rebalancing requires short routes that move bicycles from surplus to deficit stations without exceeding vehicle capacity. The $k$-delivery Traveling Salesman Problem (\kd) models this task with interchangeable units: a capacity-$K$ vehicle must serve every pickup or delivery event exactly once, keep its load between $0$ and $K$ throughout the tour, and minimize travel distance. Existing neural combinatorial optimization (NCO) solvers typically construct feasible routes one decision at a time or guide search with edge scores computed once per instance. The former enforces capacity during order generation; the latter keeps its edge guidance fixed as vehicle load changes. CARGO (Capacity-Aligned Routing via Generated Orders) separates order exploration from capacity-feasible route construction and uses the resulting route states to guide further search. To our knowledge, it is the first NCO framework tailored to \kd. \textbf{Explore} generates cyclic orders of all service events without a depot or capacity constraints, and ranks them using a capacity-aware score. \textbf{Compile} converts selected cyclic orders into provably feasible routes, reordering service events when necessary. \textbf{Refine} uses load- and position-conditioned transition statistics from these routes to guide further feasible decoding. We characterize when a cyclic order admits direct feasible traversal and prove that compilation returns a feasible route for every cyclic order with equal numbers of pickups and deliveries. Experiments on synthetic \kd{} instances and a trip-derived Shanghai road-network benchmark show that CARGO achieves the best solution quality among evaluated neural solvers. With $N$ pickups and $N$ deliveries per instance, CARGO transfers from training at $N\le 50$ to $N=100$ and $200$ without retraining, outperforms target-size-trained NCO baselines, and retains its quality advantage under spatial distribution shifts.
\end{abstract}
\keywords{Neural combinatorial optimization, \texorpdfstring{$k$}{k}-delivery traveling salesman problem, Capacity-constrained routing, Cross-size generalization}

\begin{document}
\maketitle
\pagestyle{empty}
\thispagestyle{empty}
\setlength{\leftmargini}{23.5pt}
\hypersetup{pdfcreator={LaTeX with hyperref}}

\input{introduction}
\input{method}
\input{experiments}
\input{discussion}

\clearpage
\setlength{\bibsep}{1.6pt plus .5pt minus .08pt}
\bibliographystyle{ACM-Reference-Format}
\bibliography{references}
\end{document}

%% file: introduction.tex
\section{Introduction}
Rider trips create spatial imbalances in bike-sharing systems, leaving some stations short of bicycles and others with a surplus. To maintain service availability, operators use capacity-limited vehicles to move bicycles from surplus stations to deficit stations~\cite{gan2024,raviv}. We study a static single-vehicle abstraction of this operation, formulated as the $k$-delivery Traveling Salesman Problem (\kd).

A capacity-$K$ vehicle starts empty at a depot, serves every unit pickup or delivery event exactly once, and returns to the depot. The transported units are fungible, so a bicycle collected at any surplus location may satisfy any later deficit, with no prescribed pickup--delivery pairs. Unlike the ordinary TSP, where any permutation of the cities defines a feasible tour, a \kd{} order is executable only if the vehicle load remains in $[0,K]$ throughout the tour. Prior algorithmic work on \kd{} has focused mainly on approximation guarantees, heuristics, and problem-specific formulations~\cite{caproute,charikar,gan2019,heuristics}. For neural routing, the challenge is to explore high-quality complete service orders while accounting for changing vehicle loads.

\begin{figure*}[t]
\centering
\includegraphics[width=\textwidth]{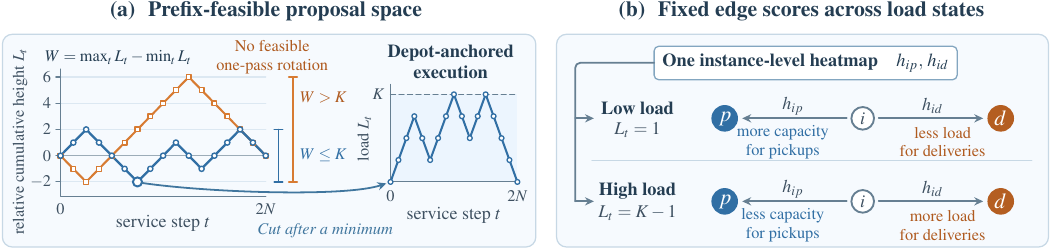}
\caption{Two neural routing interfaces for \kd. Left: capacity masks constrain load to $[0,K]$; $L_t$ is the cumulative pickup-minus-delivery count and $W$ its range (Section~\ref{sec:range}). Right: fixed edge scores cannot adapt to changing loads.}
\Description{A capacity-masked constructor and a search guided by a fixed matrix of edge scores.}
\label{fig:interfaces}
\end{figure*}

Autoregressive constructors such as the Attention Model (AM) and POMO build executable routes one service at a time~\cite{am,pomo}. A direct \kd{} adaptation assigns a signed demand to each service event and masks any candidate action that would take the load outside $[0,K]$, so every generated route prefix remains feasible. At load zero, all deliveries are masked; at load $K$, all pickups are masked; and every choice changes the set of admissible continuations. Multi-start decoding and proactive pruning expand or focus this search while maintaining feasible prefixes~\cite{mask}. Capacity masking retains access to every feasible route but requires each choice to respect the current load. Consequently, complete orders that contain short edges but require reordering to become feasible cannot serve as intermediate proposals.

Heatmap-guided methods, such as DPDP, compute a matrix of edge scores once per instance and use it to prioritize partial solutions and restrict the dynamic-programming state space~\cite{dpdp}. In the \kd{} adaptation considered here, the DP state includes the visited services and current load, allowing infeasible transitions to be rejected. However, an edge toward a pickup may be useful at low load but undesirable when the vehicle is almost full. These fixed edge scores cannot express how a transition's usefulness changes with vehicle load.

CARGO (Capacity-Aligned Routing via Generated Orders) addresses these limitations by separating order exploration from the construction of capacity-feasible routes and using the resulting route states to guide further search (\Fig{interfaces}). A \emph{circle} is a cyclic ordering of all service events, excluding the depot and having no fixed starting event. It retains neighboring service locations while leaving the starting point and direction open. \emph{Explore} generates circles without enforcing capacity during generation and ranks them with a capacity-aware score. \emph{Compile} uses each selected circle to construct routes that serve every event once with load in $[0,K]$, even when following the circle directly is infeasible. \emph{Refine} records transitions together with their vehicle loads and route positions, then uses this evidence to guide further feasible decoding.

Across synthetic Euclidean instances and trip-derived Shanghai road-network instances, CARGO achieves the best solution quality among the evaluated NCO solvers. The same checkpoints, trained at $N\le 50$, are applied at $N=100$ and $N=200$ without retraining or reselection (\emph{zero-shot size transfer}), and outperform target-size-trained NCO baselines.

Our contributions are threefold:
\begin{itemize}
\item \textbf{Capacity-aligned neural routing.} Our Explore--Compile--Refine framework connects cyclic-order proposals to state-conditioned route decoding. We characterize when a cyclic order can be executed directly, quantify this event under random ordering, and derive a capacity-aware ranking score. Compile is guaranteed to return a feasible route for every balanced circle, containing equally many pickups and deliveries.
\item \textbf{A unified NCO benchmark for \kd.} To our knowledge, we establish the first systematic NCO benchmark for the signed-unit, service-once \kd, with a unified service contract, fixed reference solutions, and independent route validation on synthetic Euclidean and trip-derived Shanghai road-network instances.
\item \textbf{Empirical performance and transfer.} CARGO achieves the best solution quality among the evaluated neural solvers, transfers from training sizes $N\le 50$ to $N=100$ and $N=200$, and retains its quality advantage under spatial distribution shifts. Ablations show complementary gains from Explore--Compile and Refine.
\end{itemize}

\section{Problem Formulation}\label{sec:problem}
A vehicle of capacity $K$ serves $N$ pickup events in $V^+$ and $N$ delivery events in $V^-$. An instance is $X=(V,\{x_i,s_i\}_{i\in V},K)$, where $V=\{0,1,\ldots,2N\}=\{0\}\cup V_s$, $V_s=V^+\cup V^-$, $V^+\cap V^-=\varnothing$, node $0$ is the depot, $|V^+|=|V^-|=N$, $x_i\in[0,1]^2$ is the coordinate of node $i$, and $s_i=+1$ for pickup and $s_i=-1$ for delivery, with $s_0=0$. Units are fungible, with no fixed pickup--delivery pairs. Transport is non-preemptive: a collected unit stays aboard until a later delivery. Larger integer demands are represented by multiple unit events at one location; for example, three required pickups become three pickup events with identical coordinates. Exactly-once service applies to events, so a physical location may be visited more than once. Distances are Euclidean: $d(i,j)=\|x_i-x_j\|_2$.

For any prefix $a_{1:t}=(a_1,\ldots,a_t)$ of distinct events in $V_s$, define its signed prefix sum, remaining events, and capacity-admissible actions as
\[
\begin{aligned}
 L_0(a)&=0,\qquad L_t(a)=\sum_{q=1}^{t}s_{a_q},\\
 U_t(a)&=V_s\setminus\{a_1,\ldots,a_t\},\\
 A_t(a)&=\{i\in U_t(a):0\le L_t(a)+s_i\le K\}.
\end{aligned}
\]
For a feasible prefix, $L_t(a)$ is the vehicle load after the first $t$ service events. A service order $\pi=(\pi_1,\ldots,\pi_{2N})$ is a permutation of $V_s$. The vehicle starts empty, and balance gives $L_{2N}(\pi)=0$. It is feasible if $0\le L_t(\pi)\le K$ for every $t$, and its depot-closed length is
\[
c(\pi)=d(0,\pi_1)+\sum_{t=1}^{2N-1}d(\pi_t,\pi_{t+1})+d(\pi_{2N},0).
\]
Under Euclidean distance, any revisit that performs no service can be shortcut without changing the load trajectory or increasing length, so this permutation restriction is without loss of optimality. Let $\Pi_K(X)$ denote the feasible service orders; the benchmark solves
\[
 \min_{\pi\in\Pi_K(X)} c(\pi).
\]

%% file: method.tex
\begin{figure*}[t]
\centering
\includegraphics[width=\textwidth]{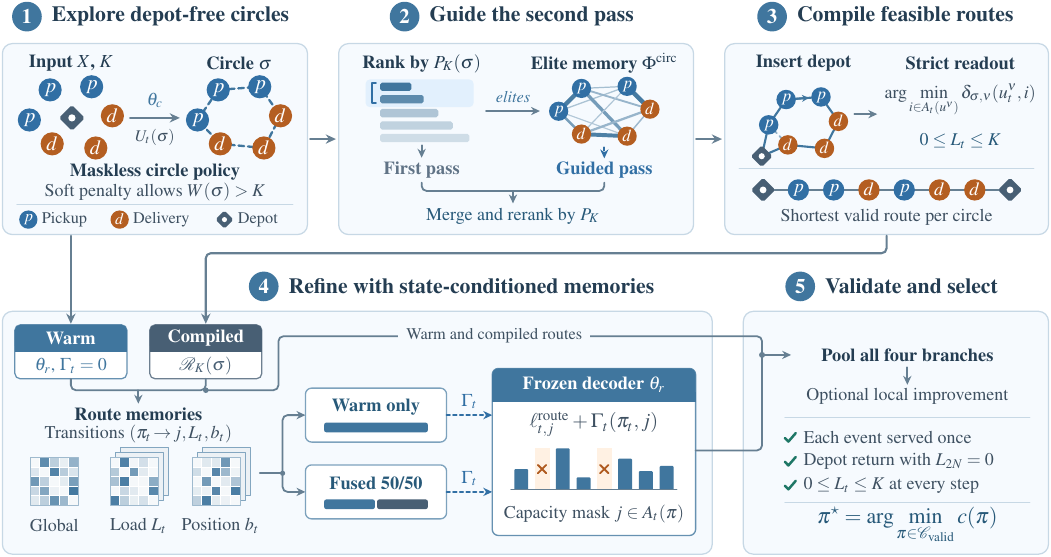}
\caption{CARGO inference. Explore uses rank-weighted undirected edges from elite circles to guide a second pass. Compile converts the best circles from the merged pool into feasible routes. Refine uses directed transitions from warm routes alone or from warm and compiled routes. The shortest independently validated route across all four branches is returned.}
\Description{Explore proposes and re-ranks circles. Compile applies strict readout. Warm routes and compiled routes provide transition memories to Refine. A validator selects the shortest feasible candidate.}
\label{fig:overview}
\end{figure*}

\section{CARGO: Explore, Compile, and Refine}
\subsection{Method overview}
CARGO uses two neural policies: one proposes cyclic orders, and one constructs feasible routes. Between them, a deterministic compiler converts selected circles into routes; their transitions supply guidance indexed by vehicle load and route position (\Fig{overview}). We reuse attention encoders and autoregressive decoders from neural routing~\cite{am,pomo}, with capacity masks for feasible route decoding. Both policies learn to predict the next event from a teacher prefix through behavior cloning (Section~\ref{sec:training}). The method-specific components are the circle proposal and ranking rules, the feasible compiler, and the transfer of compiled-route evidence to the route decoder.

\subsection{Cyclic orders and capacity feasibility}\label{sec:range}
Before describing Explore, we characterize when a proposed circle can be executed directly without reordering its events. A circle $\sigma$ is a cyclic permutation of $V_s$; rotations and reversals represent the same undirected cyclic order. Opening the circle at an edge and choosing a direction gives a linear service order, with the depot attached at both ends. A \emph{one-pass traversal} follows this order without skipping or reordering events. For any reference starting position and direction, $L_t(\sigma)$ is the cumulative signed demand; it may lie outside $[0,K]$ for an infeasible order. For $t=0,\ldots,2N$, define its running extrema and range,
\begin{equation}\label{eq:extrema}
\begin{aligned}
 L_t^{\min}(\sigma)&=\min_{0\le q\le t}L_q(\sigma),\\
 L_t^{\max}(\sigma)&=\max_{0\le q\le t}L_q(\sigma),\\
 W_t(\sigma)&=L_t^{\max}(\sigma)-L_t^{\min}(\sigma).
\end{aligned}
\end{equation}
The cyclic range is the final running range,
\begin{equation}\label{eq:range}
 W(\sigma)=W_{2N}(\sigma).
\end{equation}
The range is invariant to rotation and reversal.

\begin{proposition}[Cyclic feasibility criterion]\label{prop:range}
A circle $\sigma$ admits a one-pass feasible linear representative if and only if $W(\sigma)\le K$.
\end{proposition}
\begin{proof}
Any rotation shifts all cyclic prefix sums by the value at the new starting position, so their range remains $W(\sigma)$. A feasible rotation places these prefix sums in $[0,K]$, which requires $W(\sigma)\le K$. Conversely, starting immediately after a minimum of $L_t(\sigma)$ makes every prefix load lie in $[0,W(\sigma)]$; hence $W(\sigma)\le K$ is sufficient.
\end{proof}

For example, with $K=2$, the signed circle $(+,+,+,-,-,-)$ has $W=3$: no starting position or direction permits feasible one-pass execution. The order $(+,+,-,+,-,-)$ has $W=2$ and is feasible from the first pickup. Circles with $W\le K$ form the \emph{feasible-rotation corridor}. Capacity-masked constructors produce circles in this set and retain access to every feasible route. Searching circles with $W>K$ expands the intermediate proposals; Compile uses their cyclic neighborhoods while allowing the execution order to change.

To quantify how restrictive direct execution can be, consider an order chosen uniformly without using pickup/delivery signs (\emph{sign-blind ordering}). Its signs form a uniformly random balanced $\pm 1$ sequence: a simple symmetric random walk returning to zero after $2N$ steps, called a \emph{bridge}.

\begin{samepage}
\begin{proposition}[Feasible rotations under random ordering]\label{prop:bridge}
Let $\sigma$ be a uniformly random sign-blind cyclic order of $N$ pickups and $N$ deliveries. For universal constants $C_0,\gamma_0>0$,
\[
 \Pr(W(\sigma)\le K)\le C_0(K+1)\sqrt{N}\,e^{-\gamma_0 N/K^2}.
\]
If $N/K^2\gg\log(NK)$, this probability vanishes exponentially.
\end{proposition}
\end{samepage}
The proof bounds the probability that a bridge stays within an interval of width $K$; the supplementary material gives the argument. Direct execution becomes rare in the stated regime under this random-order model. \Prop{range} identifies when reordering is necessary, and \Prop{bridge} quantifies this need under random ordering. Explore therefore uses a soft range penalty to account for capacity without excluding circles with $W>K$. Compile then converts the selected circles into feasible routes.

\subsection{Explore: propose and rank circles}
The circle policy removes the hard capacity mask while retaining the mask on already selected events; we call this \emph{maskless} exploration. Capacity still influences generation through a soft penalty and selection through a ranking score $P_K$, which combines geometric edge lengths with pickup--delivery imbalance.

\lead{Circle encoder}
The circle policy follows attention-based neural constructive optimization over the signed geometric instance~\cite{bello,bengio,dai,joshi2019,nazari,pointer}. For shared dimension $h$, let $f_{\rm dep}:\mathbb R^2\to\mathbb R^h$ and $f_{\rm svc}:\mathbb R^3\to\mathbb R^h$ be learned linear maps. With $[\cdot\,;\cdot]$ denoting concatenation, the input embeddings are
\[
 \mathbf e_0=f_{\rm dep}(x_0),\quad
 \mathbf e_i=f_{\rm svc}([x_i;s_i]),\quad i\in V_s.
\]
The attention encoder, with embedding and encoder parameters $\theta_e$, gives $\mathbf g_i=\operatorname{Enc}_{\theta_e}(\mathbf e_0,\ldots,\mathbf e_{2N})_i$. These representations are shared by all trajectories of an instance; the depot supplies context but is never selected. The encoder is initialized from the route checkpoint and frozen during circle-decoder training (Section~\ref{sec:training}).

\lead{Maskless circle decoder}
After $t$ selected events, the circle decoder with parameters $\theta_c$ conditions on the instance $X$, the partial circle $\sigma_{1:t}$, and the prefix statistics in \eqn{extrema}; we omit the argument $\sigma$ when unambiguous. Its query uses the encoded depot at $t=0$ and the last selected representation $\mathbf g_{\sigma_t}$ thereafter, together with the normalized prefix imbalance $L_t/K$. The maskless action set is the remaining-event set $U_t(\sigma)$ defined in the problem formulation. Capacity affects the logits, not membership in $U_t(\sigma)$, through a finite penalty on additional cyclic range. The completed circle satisfies $W_{2N}=W(\sigma)$ by \eqn{range}. For a candidate $i\in U_t(\sigma)$, the range after appending $i$ is
\[
\begin{aligned}
 W_{t+1}(\sigma_{1:t},i)&=\max\{L_t^{\max},L_t+s_i\}\\
 &\quad-\min\{L_t^{\min},L_t+s_i\}.
\end{aligned}
\]
With softness $\tau_{\rng}>0$ (smaller values give a sharper response near $K$), the range penalty is
\[
\begin{aligned}
 \Delta^{\rng}_{t,i}
 &=\spx\left(\frac{W_{t+1}(\sigma_{1:t},i)-K}{\tau_{\rng}}\right)\\
 &\quad-\spx\left(\frac{W_t(\sigma)-K}{\tau_{\rng}}\right).
\end{aligned}
\]
The penalty is zero when the appended event leaves the range unchanged; increases in range are penalized more strongly near and above $K$. If $\ell^{\cir}_{t,i}$ is the raw circle logit for candidate $i$ and $\lambda_{\rng}\ge0$ is the range-prior weight, then
\begin{equation}\label{eq:circle}
 p_{\theta_c}(i\mid X,\sigma_{1:t})=
 \softmax_{i\in U_t(\sigma)}\bigl(\ell^{\cir}_{t,i}-\lambda_{\rng}\Delta^{\rng}_{t,i}\bigr).
\end{equation}
The prior favors compact cyclic ranges without becoming a hard feasibility mask.

\lead{Symmetry-aware training}
We remove the depot from teacher routes, then randomly rotate and reverse the resulting circles. We train by length-normalized teacher-forced likelihood; Section~\ref{sec:training} gives the corpora, objective, and optimization settings.

\lead{Capacity-aware selection}
Before compilation, a circle need not admit a feasible load trajectory in its original order. The range $W$ characterizes the capacity needed for direct execution, while ranking also needs to account for travel distance and where pickup--delivery imbalances occur. We rank circles using $P_K$, a capacity-aware score based on fixed-order cut accounting~\cite{gan2019}. For this calculation, each opened order is treated as a reference path whose edges may be crossed repeatedly (the \emph{path-style relaxation}). The score weights edge lengths by the crossing counts required to carry pickup--delivery imbalance across individual path cuts. \emph{Cut imbalance.} Let
\[
 \Openings(\sigma)=\{(r,\varepsilon):r=0,\ldots,2N-1,\ \varepsilon\in\{+1,-1\}\}
\]
be all choices of an opening edge $r$ and a direction $\varepsilon$ for $\sigma$. For $\nu=(r,\varepsilon)\in\Openings(\sigma)$, let
\[
(v^\nu_1,\ldots,v^\nu_{2N})=\operatorname{Traverse}(\sigma,\nu),\quad
v^\nu_0=v^\nu_{2N+1}=0,
\]
denote the linear order obtained by opening the circle at $r$ and following direction $\varepsilon$, with depot endpoints. Here $L_t(v^\nu)$ is the signed imbalance before edge $(v^\nu_t,v^\nu_{t+1})$, and $L_0(v^\nu)=L_{2N}(v^\nu)=0$. Removing an internal edge partitions this path into its first $t$ events and the rest; this partition is a \emph{path cut}. Its net imbalance requires $|L_t(v^\nu)|$ units to cross the cut. For example, when $|L_t(v^\nu)|=K+1$, one forward crossing is insufficient; at least a forward--return--forward sequence is required.

\lead{Capacity-induced multiplicity}

\begin{proposition}[Capacity-induced cut multiplicity]\label{prop:cut}
For a cut with nonzero signed imbalance $q$, consider the path-style relaxation for this cut alone, allowing the traversal to start on the net-surplus side and end on the net-deficit side. Any capacity-$K$ traversal under this relaxation crosses the cut at least
\[
 2\left\lceil\frac{|q|}{K}\right\rceil-1
\]
times. This bound is tight for an isolated cut.
\end{proposition}
\begin{proof}
Let $n_t^\to$ and $n_t^\leftarrow$ denote the forward and return crossing counts. Capacity requires $Kn_t^\to\ge |q|$, while the traversal endpoints imply $n_t^\to-n_t^\leftarrow=1$. Combining the two conditions gives
\begin{equation}\label{eq:crossing}
 n_t^\to+n_t^\leftarrow\ge 2\left\lceil\frac{|q|}{K}\right\rceil-1.
\end{equation}
One net crossing points toward the deficit side, and each additional block of at most $K$ units adds a forward--return pair; the final forward crossing may be partially loaded.
\end{proof}

For a balanced cut $L_t(v^\nu)=0$, we retain one baseline traversal so that every edge of the opened path remains represented. We therefore define the capacity multiplicity
\[
m_K(q)=\begin{cases}
 1,&q=0,\\
 2\lceil |q|/K\rceil-1,&q\ne 0.
\end{cases}
\]
\lead{Circle ranking}
Weighting edge lengths by these crossing counts and choosing the best starting position and direction yields
\begin{equation}\label{eq:rank}
 P_K(\sigma)=\min_{\nu\in\Openings(\sigma)}
 \sum_{t=0}^{2N} m_K(L_t(v^\nu))\,d(v_t^\nu,v_{t+1}^\nu).
\end{equation}
The minimization respects rotation and reversal equivalence while selecting the most favorable depot anchoring. The capacity multiplicity is the key signal in $P_K$: the same geometric edge can carry different pressure under different signed orders.

The crossing bounds are tight for isolated cuts but need not be jointly tight. We therefore use $P_K$ to rank circles; final routes are compared by their actual length $c(\pi)$. At inference, we first generate a pool of circles and retain its best-ranked members under $P_K$ (\emph{elites}). Their rank-weighted undirected adjacency counts form a \emph{circle memory}, which favors event pairs that recur as neighbors in highly ranked circles. This memory biases a second proposal pass without parameter updates; normalized ranks and adjacencies support longer circles with shared parameters. We merge the two pools, rank them again by $P_K$, and pass the highest-ranked circles to Compile. The relevant experimental details are provided in the supplementary material.

\subsection{Compile: guaranteed feasible readout}
Compile uses a retained circle's edge lengths to choose a feasible execution order. Let $\Variants(\sigma)\subseteq\Openings(\sigma)$ be the registered variants used by Compile; its profile-specific cardinality controls compilation effort and is reported in the supplementary material. For each $\nu=(r,\varepsilon)\in\Variants(\sigma)$, insert the depot at the opening indexed by $r$ and let $\delta_{\sigma,\nu}(i,j)$ be the smaller of the two sums of edge lengths $d$ along the augmented cycle between $i$ and $j$. Set $u^\nu_0=0$. This deterministic conversion, called \emph{strict readout}, repeatedly chooses the closest admissible event,
\begin{equation}\label{eq:readout}
 u_{t+1}^\nu\in\argmin_{i\in A_t(u^\nu)}\delta_{\sigma,\nu}(u_t^\nu,i),
\end{equation}
with deterministic tie breaking. Distances come from the circle, while $A_t$ enforces capacity and excludes already served events. The compiler collects the resulting routes in
\[
 \RouteSet_K(\sigma)=\{u^\nu:\nu\in\Variants(\sigma)\}.
\]
\Prop{termination} establishes that strict readout always terminates with a feasible route.

\begin{proposition}[Feasibility and termination of strict readout]\label{prop:termination}
For every balanced circle $\sigma$, $K\ge 1$, and $\nu\in\Variants(\sigma)$, strict readout returns $u^\nu\in\Pi_K(X)$ after exactly $2N$ decisions. Hence $\RouteSet_K(\sigma)$ is nonempty whenever $\Variants(\sigma)$ is nonempty, even when $W(\sigma)>K$.
\end{proposition}
\begin{proof}
The instance has equal numbers of pickups and deliveries. When $L_t(u^\nu)=0$, their remaining counts in $U_t(u^\nu)$ are equal; if events remain, a pickup is available and admissible. If $L_t(u^\nu)>0$, more pickups than deliveries have been served, so at least one delivery remains and is admissible. Hence the admissible set in \eqn{readout} is never empty. Each decision removes exactly one event from $U_t(u^\nu)$ while preserving $0\le L_t(u^\nu)\le K$. The process therefore terminates after exactly $2N$ decisions and returns a service-once order in $\Pi_K(X)$.
\end{proof}

Thus $\RouteSet_K(\sigma)\subseteq\Pi_K(X)$; every member is independently validated before entering downstream candidate pools. Moreover, compilation turns an unanchored cyclic neighborhood into transitions labeled by exact load and relative position, which are the state-conditioned observations consumed by Refine.

\input{table1}

\subsection{Refine: state-conditioned route guidance}
Recovered routes attach exact load and position labels to circle-derived transitions. CARGO summarizes these labeled transitions in three complementary memories. The global memory records transitions that recur across strong routes; the load-conditioned memory distinguishes transitions whose usefulness changes with vehicle load; and the position-conditioned memory separates early, middle, and late route behavior. For a route prefix $\pi_{1:t}$, set $\pi_0=0$ so that the same notation covers the first depot-to-service transition. Let $\NormMemory^{\rm glob}_{i,j}$, $\NormMemory^{\rm load}_{k,i,j}$, and $\NormMemory^{\rm pos}_{b,i,j}$ denote their positive normalized transition statistics, where $k\in\{0,\ldots,K\}$ indexes load. The load-conditioned tensor is indexed by the exact pre-action load $L_t(\pi)\in\{0,\ldots,K\}$, and $b_t$ is the registered bin for relative position $t/(2N)$. With nonnegative effective weights $\beta_g$, $\beta_\ell$, and $\beta_p$, the route bias is
\begin{equation}\label{eq:bias}
\begin{aligned}
 \Gamma_t(\pi_t,j)&=\beta_g\log\NormMemory^{\rm glob}_{\pi_t,j}\\
 &\quad+\beta_\ell\log\NormMemory^{\rm load}_{L_t(\pi),\pi_t,j}\\
 &\quad+\beta_p\log\NormMemory^{\rm pos}_{b_t,\pi_t,j}.
\end{aligned}
\end{equation}

These statistics combine compiled routes with \emph{warm routes}, sampled from the frozen route decoder without the memory bias; elites are the retained routes with lowest length. The resulting bias is added to a frozen route decoder. The supplementary material specifies normalization, position binning, source fusion, and all registered values. If $\ell^{\rte}_{t,j}$ is the native logit of the frozen route decoder with parameters $\theta_r$, whose query includes the relative load $L_t(\pi)/K$, decoding uses
\begin{equation}\label{eq:route}
 p_{\theta_r}(j\mid X,\pi_{1:t})=
 \softmax_{j\in A_t(\pi)}\bigl(\ell^{\rte}_{t,j}+\Gamma_t(\pi_t,j)\bigr).
\end{equation}
Because the softmax is restricted to $A_t(\pi)$, the memory bias only reorders admissible events and cannot violate feasibility; the balance argument in \Prop{termination} ensures that $A_t(\pi)$ remains nonempty until completion.

Refine produces additional feasible candidates rather than modifying compiled routes in place. Let $\Cvalid$ be the union of independently validated compiled, warm-route, and Refine candidates. CARGO returns
\[
 \pi^\star=\argmin_{\pi\in\Cvalid}c(\pi).
\]

%% file: table1.tex
\begin{table*}[t]
\tblsetup
\caption{Mean gap to the best-known solution (BKS; \%, top) and runtime (s, bottom). Bold: best learned gap. All learned routes are valid. $\dagger$: LKH-10 at $(200,5)$ is valid on 46/50 instances; gap averages 46, runtime all 50.}
\label{tab:main}
\begin{tabular*}{\textwidth}{@{\hskip\tabcolsep\extracolsep{\fill}}l*{7}{r}}
\toprule
&\multicolumn{2}{c}{$N=50$}&\multicolumn{2}{c}{$N=100$ zero-shot}&\multicolumn{3}{c}{$N=200$ zero-shot}\\
\cmidrule(lr){2-3}\cmidrule(lr){4-5}\cmidrule(lr){6-8}
Method & $K=3$ & $K=5$ & $K=5$ & $K=10$ & $K=5$ & $K=10$ & $K=20$ \\
\midrule
POMO & \celltwo{10.391}{0.018} & \celltwo{11.739}{0.018} & \celltwo{20.778}{0.058} & \celltwo{21.490}{0.058} & \celltwo{36.223}{0.314} & \celltwo{44.408}{0.289} & \celltwo{45.034}{0.323} \\
AM & \celltwo{16.394}{0.208} & \celltwo{18.042}{0.210} & \celltwo{32.767}{0.801} & \celltwo{34.000}{0.797} & \celltwo{52.438}{3.084} & \celltwo{62.335}{3.068} & \celltwo{63.934}{3.119} \\
CaDA & \celltwo{8.900}{0.022} & \celltwo{9.910}{0.022} & \celltwo{18.463}{0.065} & \celltwo{18.961}{0.061} & \celltwo{32.009}{0.324} & \celltwo{41.930}{0.316} & \celltwo{42.458}{0.314} \\
CaR & \celltwo{24.910}{0.253} & \celltwo{29.619}{0.255} & \celltwo{42.703}{0.311} & \celltwo{40.217}{0.319} & \celltwo{50.051}{0.438} & \celltwo{57.767}{0.435} & \celltwo{51.286}{0.435} \\
LRBS & \celltwo{24.243}{1.245} & \celltwo{31.114}{0.737} & \celltwo{43.150}{0.929} & \celltwo{40.461}{0.732} & \celltwo{50.945}{1.034} & \celltwo{57.951}{0.770} & \celltwo{51.362}{0.779} \\
DPDP & \celltwo{36.108}{2.054} & \celltwo{32.927}{2.275} & \celltwo{47.826}{21.999} & \celltwo{48.894}{23.005} & \celltwo{37.673}{313.708} & \celltwo{47.132}{323.520} & \celltwo{47.308}{328.248} \\
HPN-PDP & \celltwo{13.993}{10.124} & \celltwo{13.697}{7.990} & \celltwo{59.367}{38.159} & \celltwo{62.018}{38.173} & \celltwo{134.610}{182.101} & \celltwo{157.830}{181.450} & \celltwo{166.765}{182.984} \\
\midrule
CARGO-Fast & \celltwo{7.203}{0.091} & \celltwo{4.934}{0.088} & \celltwo{13.560}{0.255} & \celltwo{9.378}{0.266} & \celltwo{19.183}{1.241} & \celltwo{21.521}{1.292} & \celltwo{19.911}{1.310} \\
CARGO & \celltwo{\textbf{2.212}}{8.156} & \celltwo{\textbf{2.146}}{8.115} & \celltwo{\textbf{5.139}}{4.884} & \celltwo{\textbf{4.177}}{4.271} & \celltwo{\textbf{6.207}}{20.203} & \celltwo{\textbf{10.043}}{20.343} & \celltwo{\textbf{8.686}}{20.898} \\
\midrule
CapRoute & \celltwo{69.506}{0.123} & \celltwo{58.979}{0.091} & \celltwo{61.383}{0.495} & \celltwo{34.720}{0.464} & \celltwo{53.830}{3.164} & \celltwo{35.072}{3.117} & \celltwo{22.825}{3.146} \\
$k$-Delivery & \celltwo{34.800}{0.079} & \celltwo{29.567}{0.091} & \celltwo{37.677}{0.488} & \celltwo{26.570}{0.478} & \celltwo{34.458}{3.112} & \celltwo{30.276}{3.155} & \celltwo{18.835}{3.185} \\
\midrule
LKH-10 & \celltwo{1.006}{197.500} & \celltwo{0.437}{63.018} & \celltwo{3.046}{583.698} & \celltwo{0.461}{134.422} & \celltwo{6.276$^\dagger$}{603.247} & \celltwo{2.125}{603.302} & \celltwo{0.770}{203.167} \\
LKH-100 & \celltwo{0.065}{1938.495} & \celltwo{0.000}{728.919} & \celltwo{0.083}{9340.014} & \celltwo{0.045}{1342.734} & \celltwo{3.079}{6036.536} & \celltwo{0.934}{6034.613} & \celltwo{0.311}{2028.286} \\
\bottomrule
\end{tabular*}
\end{table*}

%% file: experiments.tex
\section{Experiments: Quality, Transfer, and Efficiency}
We ask whether CARGO improves solution quality and efficiency (\textbf{RQ1}), transfers across scale, spatial distributions, and road distances (\textbf{RQ2}), and benefits from both Explore--Compile and Refine (\textbf{RQ3}).

\subsection{Protocol}
\lead{Problem setup}
We evaluate seven uniformly sampled Euclidean groups: $K\in\{3,5\}$ at $N=50$, $K\in\{5,10\}$ at $N=100$, and $K\in\{5,10,20\}$ at $N=200$, using 300, 100, and 50 instances per group, respectively. Primary learned checkpoints are trained at small scales and frozen for transfer; CARGO uses the $N\le 50$ corpora in Section~\ref{sec:training}. “Zero-shot” permits size-scaled inference but no retraining or reselection on target instances. We also use ten trip-derived Shanghai cases ($N=500$, $K=40$) constructed from an August 2016 Mobike sample\footnote{\url{https://github.com/willliu1995/Mobike-Tableau}} and OpenStreetMap shortest-path distances.\footnote{Map data \textcopyright{} OpenStreetMap contributors: \url{https://www.openstreetmap.org/copyright}.}

\lead{Comparisons and evaluation}
We compare CARGO against four neural constructors---AM, POMO, HPN-PDP, and CaDA~\cite{hpn,am,pomo,cada}; three learned-search methods---CaR, LRBS, and DPDP~\cite{car,lrbs,dpdp}; two approximation references---CapRoute and $k$-Delivery~\cite{caproute,gan2019}; and modified LKH-3 with 10- and 100-run budgets~\cite{lkh,lkh3}. All methods follow the shared service contract, and one validator recomputes route length and checks depot closure, exactly-once service, prefix loads in $[0,K]$, and zero terminal load. The supplementary material details task adaptations and registered inference budgets. For frozen-archive BKS $\bks$, we report $\operatorname{Gap}(\pi)=100(c(\pi)-\bks)/\bks$, averaging by $(N,K)$ in the main table and by scale in the controls. Fast and Standard share checkpoints but use different registered inference effort. All experiments use an NVIDIA RTX 4090. \Tab{main} reports end-to-end seconds per instance under a 16-logical-CPU quota. Timing details and paired intervals are in the supplement.

\subsection{Training and Teacher Construction}\label{sec:training}
\lead{Teacher corpora}
CARGO learns its circle and route policies by behavior cloning on feasible service orders from instances with $N\le 50$. The $N=50$ route teachers are generated by an existing POMO-style behavior-cloning policy followed by feasibility-preserving post-processing; the $N=20$ route teachers are generated by modified LKH-3. The teacher routes form an offline supervision corpus, separate from the per-instance candidate pools and memories constructed during inference.

\begin{table}[t]
\centering
\caption{Scale-level macro BKS gap (\%, $\downarrow$). Parentheses: increase over full CARGO. CARGO is trained only at $N\le 50$.}
\label{tab:control}
\begin{tabular*}{\columnwidth}{@{\extracolsep{\fill}}lrrr@{}}
\toprule
Control & $N=50$ & $N=100$ & $N=200$\\
\midrule
Full CARGO & \textbf{2.179} & \textbf{4.658} & \textbf{8.312}\\
Refine & \celltwo{2.698}{+0.519} & \celltwo{5.584}{+0.926} & \celltwo{10.410}{+2.098}\\
Explore--Compile & \celltwo{5.911}{+3.732} & \celltwo{9.455}{+4.797} & \celltwo{13.775}{+5.463}\\
\midrule
POMO, target $N$ & -- & 16.410 & 27.998\\
CaDA, target $N$ & -- & 13.584 & 21.958\\
\bottomrule
\end{tabular*}
\end{table}

\begin{table}[t]
\centering
\caption{Mean route length on 50 $(N,K)=(100,5)$ instances per distribution. Bold: best fully valid method.}
\label{tab:shift}
\begin{tabular*}{\columnwidth}{@{\extracolsep{\fill}}lrr@{}}
\toprule
Method & Two-region & Four-cluster\\
\midrule
POMO & 31.572 & 30.135\\
AM & 39.808 & 42.923\\
CaDA & 34.747 & 32.641\\
CaR & 39.596 & 43.821\\
LRBS & 38.776 & 40.511\\
DPDP & 31.355 & 29.306\\
HPN-PDP & 39.820 & 33.507\\
\midrule
CARGO & \textbf{28.315} & \textbf{27.053}\\
\midrule
CapRoute & 56.432 & 61.532\\
$k$-Delivery & 32.246 & 28.196\\
\bottomrule
\end{tabular*}
\end{table}

\lead{Supervision and optimization}
For the circle policy, removing the depot and randomly rotating and reversing each teacher route gives a target $\tilde{\sigma}$. The policy minimizes the length-normalized negative log-likelihood
\begin{equation}\label{eq:training}
\mathcal L_{\cir}(\theta_c)=-\mathbb E\left[
\frac{1}{2N}\sum_{t=1}^{2N}\log p_{\theta_c}(\tilde{\sigma}_t\mid X,\tilde{\sigma}_{<t})\right].
\end{equation}
The route policy instead uses teacher forcing on the original feasible depot-anchored orders, retaining their exact load states. The circle encoder remains frozen during training. Checkpoints are selected using validation, with test instances excluded from training and selection, and then frozen for evaluation. The supplementary material details corpus composition, teacher generation, and the complete training configuration.

\subsection{Results}
\lead{Quality and frozen transfer (RQ1--RQ2)}
\Tab{main} compares methods under the shared service contract. CARGO-Standard has the lowest learned gap in all seven groups, followed by CARGO-Fast; every learned row is valid. At shared $K=5$, CARGO's gap grows from 2.146\% to 6.207\% between $N=50$ and $N=200$, whereas frozen CaDA grows from 9.910\% to 32.009\%. This widening margin supports transfer through shared node parameters, relative-state features, per-instance memories, and $P_K$ ranks. \Prop{termination} and the hard action set in Refine preserve feasibility across sizes.

\begin{table}[t]
\centering
\caption{Shanghai transfer on ten $(500,40)$ cases: mean road length and time; bold is best learned, and all routes are valid.}
\label{tab:shanghai}
\begin{tabular*}{\columnwidth}{@{\extracolsep{\fill}}lrr@{}}
\toprule
Method & Road (km, $\downarrow$) & Time (s, $\downarrow$)\\
\midrule
POMO & 1167.1 & 1.29\\
CaDA & 1143.6 & 1.08\\
CARGO-Fast & 848.8 & 4.90\\
CARGO-Standard & \textbf{750.5} & 99.28\\
\midrule
LKH-10 & 566.3 & 1184.63\\
\bottomrule
\end{tabular*}
\end{table}

\lead{Target-size training control (RQ2)}
Training at the target size improves POMO and CaDA (\Tab{control}). CARGO, trained only on instances with $N\le 50$, still outperforms target-size-trained POMO and CaDA at both $N=100$ and $N=200$. \Tab{main} shows that POMO and CaDA are faster but have much larger gaps, with Fast the strongest learned method outside Standard. Moving from Fast to Standard improves every group and, at $N=200$, removes roughly 11--13 gap points for about $16\times$ the runtime. LKH-100 reaches lower gaps at 90--1912$\times$ Standard's time, while LKH-10 lacks full coverage on $(200,5)$.

\begin{figure*}[t]
\centering
\includegraphics[width=.95\textwidth]{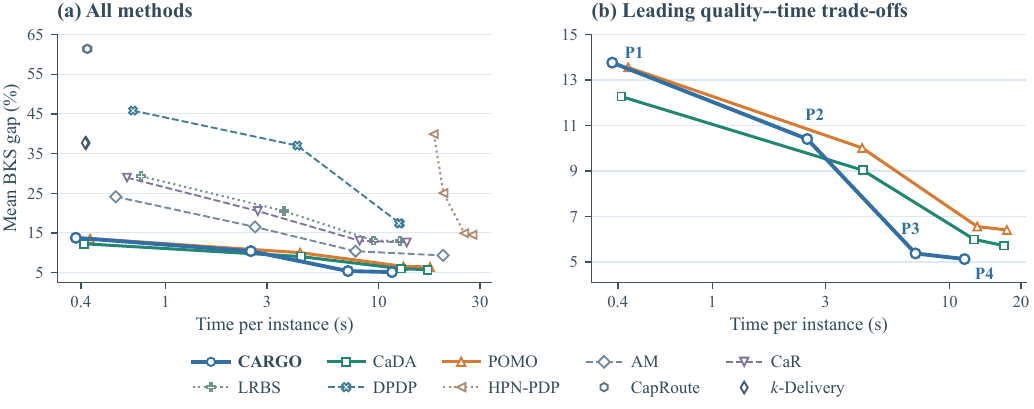}
\caption{Quality--time trade-off on 100 $(N,K)=(100,5)$ instances: all methods (left) and leading neural solvers (right). P1--P4: CARGO's four inference configurations. All routes are valid; lower and left are better.}
\Description{Two plots of mean BKS gap against seconds per instance compare all methods and the leading neural solvers.}
\label{fig:time}
\end{figure*}

\lead{Quality--time trade-off (RQ1)}
We evaluate four inference configurations (P1--P4) on all 100 $(N,K)=(100,5)$ instances. Baseline budgets are set from CARGO's measured runtime. Learned baselines also receive the post-processing used in CARGO's optional feasible refinement. \Fig{time} plots measured end-to-end time per instance, obtained from whole-batch runtime; all reported routes are valid. At P3 and P4, CARGO reaches gaps of 5.377\% and 5.130\% in 7.191 and 11.573 seconds, compared with 5.993\% and 5.720\% in 12.712 and 17.006 seconds for CaDA, the strongest corresponding learned baseline. An additional comparison using runtime allowances based on CARGO-Fast covers all seven groups. CARGO achieves lower mean gaps than all learned baselines using their native pipelines. Complete results are in the supplementary material.

\lead{Spatial-distribution transfer (RQ2)}
Without retraining, we evaluate the models on two new $(N,K)=(100,5)$ distributions, with 50 instances each. \emph{Two-region} separates pickup and delivery events into opposite spatial halves; \emph{four-cluster} creates four spatial clusters with local pickup--delivery imbalance and global balance. Iterative baselines receive runtime allowances based on CARGO on the same instance; deterministic constructors run once. \Tab{shift} reports mean route length; validity details are in the supplement. CARGO remains valid on all instances and reduces mean length by 9.70\% and 4.05\% relative to the best fully valid baselines, DPDP and $k$-Delivery, respectively. These tests extend the uniform-distribution evaluation to shifts in spatial structure and signed-demand organization without retraining.

\lead{Shanghai transfer (RQ2)}
Without road-specific training, both CARGO modes outperform POMO and CaDA in \Tab{shanghai}, with Standard the best learned solver; at 4.90 seconds per instance, Fast remains in their single-digit-second regime while reducing their road lengths by 27.3\% and 25.8\%, respectively.

\lead{Mechanism evidence (RQ3)}
At the Standard operating point, Refine alone stays closer to the full model than Explore--Compile alone, identifying exact route-state evidence as the larger direct gain. Yet removing Explore--Compile costs 0.519 points at $N=50$ and 2.098 at $N=200$, so its value grows with scale. The full model remains best throughout; paired intervals exclude zero.

\lead{Training stability}
Across three training replicates, CARGO has scale-level mean gaps of $2.168\pm0.047\%$, $4.680\pm0.029\%$, and $8.269\pm0.098\%$ at $N=50$, 100, and 200, respectively, remaining below POMO and CaDA. These replicates reuse fixed warm starts and teacher corpora; complete results are in the supplement.

%% file: discussion.tex
\section{Related Work}
\lead{Classical rebalancing and routing}
Static rebalancing connects inventories with capacitated routing~\cite{benchimol,chemla,raviv}, including demand intervals and joint inventory-routing decisions~\cite{dellamico,erdogan,schuijbroek}. Approximation and structural analyses address \kd{}~\cite{tree,caproute,charikar,heuristics}. Gan and Zhang~\cite{gan2019} solve routing on a fixed circle and apply it to general graphs. CARGO builds on this separation of order selection and feasible traversal, adding learned circle proposals and transferring compiled-route evidence to neural decoding.

\lead{Neural construction}
Attention-based route construction~\cite{cappart,am,pomo} supports increasingly varied constraints. MVMoE uses gated experts~\cite{mvmoe}, while RouteFinder combines routing attributes with adapters~\cite{routefinder}. CaDA combines constraint prompts with global and sparse attention~\cite{cada}, while other methods anticipate infeasibility through masks~\cite{mask} or condition decoding on load~\cite{hpn}. CARGO retains attention and capacity masking for route decoding, and adds circle proposals with deterministic feasible compilation.

\lead{Learning-guided search}
DPDP restricts dynamic programming using neural heatmaps~\cite{dpdp}. NeuroLKH predicts edge scores and node penalties for LKH~\cite{neurolkh}. Beam search uses rollouts~\cite{lrbs,sgbs}, and learned neighborhoods or rewriting improve routes~\cite{rewrite,nlns,ma2022,dact}. CaR jointly learns construction and feasibility refinement~\cite{car}. CARGO restores feasibility deterministically, then guides decoding with compiled-route transitions indexed by load and position.

\lead{Generalization across sizes and distributions}
Size and distribution shifts challenge learned routing~\cite{joshi2022}. Heatmap transfer and distillation reuse knowledge across instances~\cite{distill,fu}; symmetry and equivalent-state representations support transferable policies~\cite{bqnco,symnco}. LEHD refreshes relations between available nodes during decoding~\cite{lehd}. Partitioning and delegation divide larger problems into smaller ones~\cite{delegate,htsp,glop}. EAS updates selected parameters during search~\cite{eas}, while COMPASS explores a latent policy space~\cite{compass}. CARGO applies frozen policies to the full instance, rebuilding route memories from its feasible candidates.

\section{Conclusion and Limitations}
CARGO separates service-order exploration from capacity-feasible route construction and uses the load and position information in the resulting routes to guide further search. Our analysis characterizes when a cyclic order can be executed directly and proves that compilation converts any balanced cyclic proposal into a feasible route.

CARGO achieves the best solution quality among the evaluated neural solvers across seven synthetic groups. Trained only on instances with $N\le 50$, CARGO still outperforms target-size-trained POMO and CaDA at $N=100$ and $N=200$, and transfers to spatial shifts and Shanghai road-network instances without retraining. Quality--time comparisons and ablations further show that the framework can improve the trade-off between solution quality and efficiency, with complementary gains from circle exploration and route refinement.

This study considers a single vehicle transporting interchangeable units under static demand; broader demand distributions and road networks remain to be evaluated. Extending the framework to dynamic demand and coordinated fleets requires further feasibility and allocation mechanisms.